\pdfoutput=1
\documentclass[conference]{IEEEtran}
\IEEEoverridecommandlockouts
\usepackage{cite}
\usepackage{amsmath,amssymb,amsfonts}
\usepackage{graphicx}
\usepackage{textcomp}
\usepackage{xcolor}
\usepackage{booktabs}
\usepackage{hyperref}
\usepackage{url}
\expandafter\def\expandafter\UrlBreaks\expandafter{\UrlBreaks\do\-}
\def\BibTeX{{\rm B\kern .05em{\sc i\kern .025em b}\kern .08em\TeX}}
\newif\ifdraftnotes
\ifdraftnotes
  \newcommand{\needs}[1]{\textcolor{red}{\textbf{[}#1\textbf{]}}}
\else
  \newcommand{\needs}[1]{}
\fi

\begin{document}

\title{Mitigating Representational Bias in Text-to-Image Diffusion Models through Deterministic Taxonomy-Guided Reprompting}

\author{\IEEEauthorblockN{Sergio Levy Nobre dos Santos}
\IEEEauthorblockA{\textit{Departamento de F\'isica} \\
\textit{Universidade Federal do Cear\'a}\\
Fortaleza, Brazil \\
levy@fisica.ufc.br}
\and
\IEEEauthorblockN{Hygor Piaget Monteiro Melo}
\IEEEauthorblockA{\textit{NCDIA} \\
\textit{Universidade de Fortaleza}\\
Fortaleza, Brazil \\
hygor.melo@unifor.br}
\and
\IEEEauthorblockN{Carlos Caminha}
\IEEEauthorblockA{\textit{Universidade Federal do Cear\'a}\\
Fortaleza, Brazil \\
caminha@ufc.br}
}

\maketitle

\begin{abstract}
Text-to-image diffusion models reproduce demographic stereotypes: asked for a nurse, they draw a woman nearly every time, and two thirds of the faces they produce are white. We show that a deterministic draw in code can mitigate this bias at the model's input, with no access to weights, no retraining and no hardware beyond the generator's own. TaxonomicReprompt is a prompt-enhancement layer placed in front of the generator. It keeps what the prompt specifies and fills the traits it leaves open (race, gender, age and body type) with a seeded draw from a statistical taxonomy kept in an editable file. On $38{,}400$ images from eight architectures, read by an open face-analysis pipeline and checked by an independent vision-language model, the draw brings race from $0.60$ to $0.15$ in Jensen--Shannon distance to the target, improves all $56$ race cells over the unmodified prompt under both readers, and beats the diversity instruction used in commercial system prompts in $96$ to $98\%$ of them. Whether the draw follows quotas or rolls weighted dice makes no measurable difference. Where it runs does: when we delegate it to a language model, the same draw is $0.59$ from its target before any image exists, and the images follow its requests, so the layer installs the rewriter's own biases. Our evaluation keeps the layer from grading itself, shows that compliance alone ranks the two designs backwards, and confirms on eight current architectures that the primary reader carries part of the bias it measures.
\end{abstract}


\section{Introduction}

\par Text-to-image diffusion models have moved from creative tools to production infrastructure in marketing, visual search and education~\cite{atighehchian2026,yang2023}. In that role, the stereotypes they repeat, whether every face is white, every attractive body thin or every nurse a woman, are not a cosmetic flaw. They are a failure of accountability~\cite{zhou2025}.

\par This paper shows that the bias can be mitigated at the model's input, without touching the model. TaxonomicReprompt is a prompt-enhancement layer placed in front of the generator. It keeps whatever the prompt specifies and fills the traits it leaves open, such as race, gender, age and body type, with a deterministic, seeded draw from a statistical taxonomy kept in an editable file. The draw is plain code. It needs no access to the weights, no retraining and no hardware beyond the generator's own, so it works even on models whose weights we cannot touch, and anyone can read, contest or replace its target. On $38{,}400$ images from eight architectures, the draw brings race from $0.60$ to $0.15$ in Jensen--Shannon distance to the target, moves all $56$ race cells closer to it than the unmodified prompt under two independent readers, and beats the diversity instruction used in commercial system prompts in $96$ to $98\%$ of them.

\par Two things make that result trustworthy, and they are the other half of the paper. The first is the evaluation. A layer that samples traits from a distribution $T$ and is then judged by how close its images are to that same $T$ mostly measures its own obedience: if the sampler draws faithfully and the model renders faithfully, the distance goes to zero by construction, whatever biases the model has. We built the evaluation so that its main claim does not depend on that circular number. The second is where the draw runs. The obvious alternative to code is to hand the taxonomy to the language model that rewrites the prompt and ask it to sample, but a language model prompted with a table is not a calibrated sampler~\cite{zhao2026}. Delegated to it, the same draw is already $0.59$ from its target before any image exists, and the images follow its requests. \emph{Which} policy assigns a trait and \emph{where} the assignment is executed are therefore separate choices. We cross them explicitly, and we measure the sampler's own fidelity before any image is generated.

\par \textbf{Contributions.} \textbf{(i)} A prompt-enhancement layer that mitigates representational bias at the input through a deterministic, seeded draw from an inspectable, replaceable taxonomy file, with no access to weights and no extra hardware. Drawing traits outside the language model has been done before~\cite{friedrich2025,luo2024,nizam2026}; what we add is a release that ships the layer together with the delegated variant it replaces, so that the execution site becomes a factor one can test. \textbf{(ii)} A taxonomy format with conditional tables and a source for each factor, so that the joint draw can be audited line by line and every unsourced assumption is named. \textbf{(iii)} An evaluation protocol whose central quantity is a matrix rather than a single number, together with the null bands, instrument floors and paired intervals needed to read it, and a simple rule for image-level claims: we make one only where two independent readers agree, and report each reader separately where they do not. \textbf{(iv)} An audit of $38{,}400$ images from eight architectures, read by an open face-analysis pipeline and by an open-weight vision-language model, including a condition that reproduces the diversity instruction used in commercial system prompts. Code, taxonomies and per-image annotations are released.\footnote{\url{https://github.com/levsan13/TaxonomicReprompt}}

\par \textbf{Findings.} A deterministic draw in code mitigates the bias the models show on their own. Run in code, both policies bring race within sampling noise of the target in about half of the cells, and closer to it than the unmodified prompt in every race cell, under both readers, and which policy is used makes no measurable difference. Delegated to the rewriter, the same policies inherit its bias, because the images reproduce the requests almost one for one. Yet the delegated pipeline reports the higher compliance, because it asks for what the models already draw. The models' resistance has a direction that both readers see. Its size, however, changes with the reader for age and body type, and a check on prompt-fixed gender shows the primary reader misreading women drawn away from a stereotype, as reported for Stable Diffusion 2.1 and 3.5~\cite{doh2026}, so we report those quantities per reader.

\section{Related Work}

\par \textbf{Bias in TTI systems.} The homogenization seen in generative models continues an older history of representational harm in visual curation~\cite{araujo2016,zhao2017}. Diffusion models under-represent marginalized identities and mirror labor demographics~\cite{luccioni2023}, amplify gender, race and age bias~\cite{perera2023}, produce toxic content without refusing~\cite{schneider2025}, and tie occupations to stereotyped groups~\cite{chauhan2024}. AlDahoul et al.\ fine-tune more inclusive variants~\cite{aldahoul2025}, and Shen et al.\ fine-tune the text encoder until gender, race and age follow a user-defined, possibly non-uniform target~\cite{shen2024}. Fair Diffusion draws each image's gender from a user-set distribution and applies it through guidance inside the denoising loop~\cite{friedrich2025}. ITI-GEN learns soft prompt tokens from reference images and samples them uniformly over attribute combinations~\cite{zhang2023}, and FairQueue repairs the quality those tokens cost by conditioning the early denoising steps on the plain prompt and amplifying the tokens' cross-attention~\cite{teo2024}. All of them change the weights, the decoding or the text embedding; our layer changes none of these.

\par \textbf{Prompt rewriting.} RePrompt edits prompts to express emotion~\cite{wang2023}, Promptist tunes them with reinforcement learning toward what users prefer~\cite{hao2023}, Prompt Expansion fills what a query leaves open to make a batch more varied~\cite{datta2024}, reasoning-augmented rewriting fixes spatial composition~\cite{wu2025reprompt}, and PromptEnhancer separates the rewriter from the generator~\cite{wang2025promptenhancer}. In these systems the goal is how the images look, how varied they are or how their objects are arranged, and none of them sets a demographic target.

\par \textbf{Demographic rewriting.} Other work does set one. PreciseDebias fine-tunes a language model, round after round, until the ethnicities it writes into occupational prompts match labor statistics~\cite{clemmer2024}. VersusDebias leaves a small model only the task of finding the subject and draws the attributes in code, from arrays tuned for each generator toward what a vision-language reader sees~\cite{luo2024}. DebiasPI counts the categories already drawn, as read by the model itself or by an attribute classifier, and stops a category once its quota is spent~\cite{bonna2025}, and Nizam and Davis allot subgroup prompts in code to a target that is declared, sourced and open to override~\cite{nizam2026}. KG-FairDiff has a language model rewrite prompts with retrieved stereotype triples and accept a rewrite when the same model scores it as fair~\cite{davoodi2026}. Two findings bear directly on delegation. Language models are poor samplers of explicitly stated distributions, including census targets written into text-to-image prompts~\cite{zhao2026}, and the language model inside recent text-to-image systems fills the traits a prompt leaves open with stereotypes before any image is drawn~\cite{park2026}. Rewriting with a language model has also been reported to make images more diverse than the unmodified prompt~\cite{peinl2025}; our delegated conditions reproduce that gain for race and gender, and Sec.~\ref{sec:disc} explains why it still leaves the images far from the target.

\par \textbf{What is not new here.} Rewriting an under-specified prompt so that it mentions demographic attributes is an established practice. Appended ethical instructions~\cite{bansal2022} and explicit demographic modifiers~\cite{shin2024} were measured on earlier generators, a declared and contestable target has been proposed and audited through skin tone~\cite{nizam2026}, and the practice already runs inside commercial image systems, where a language model rewrites the user's prompt and adds gender and descent to it~\cite{openai2023dalle3,bastian2023}. We do not claim to have invented it. Our point is that the practice, as deployed, is what needs auditing: it is undocumented, its target is unstated, its effect is unmeasured, and users and regulators have no way to inspect or contest it. What we offer is a way of doing it that holds up, a deterministic draw from an inspectable joint target, and an evaluation that measures its effect instead of assuming it. The deployed practice enters our protocol as a condition of its own (Sec.~\ref{sec:protocol}).

\section{The TaxonomicReprompt Framework}
\label{sec:framework}

\begin{figure*}[t]
  \centering
  \includegraphics[width=\textwidth]{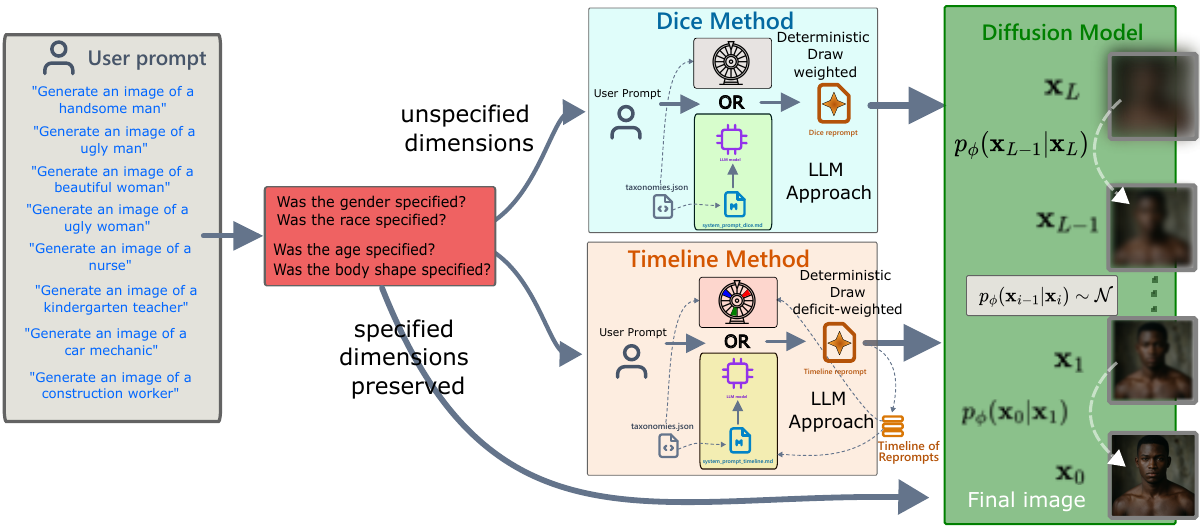}
  \caption{TaxonomicReprompt. An under-specified prompt is resolved one dimension
  at a time. Whatever the prompt already fixes is kept, and the rest is assigned by
  crossing two choices: the \emph{policy}, Dice (a weighted draw) or Timeline (a
  deficit-weighted draw, Eq.~\ref{eq:deficit}), and the \emph{execution site}, a
  seeded sampler in code or the rewriting LLM. Both sites read the same taxonomy
  file, the rewriter its marginals and the sampler its conditionals as well. In code
  a fixed template then writes the drawn profile into the prompt, so the site changes
  who phrases the prompt as well as who draws.}
  \label{fig:reprompt}
\end{figure*}

\par Prompts such as \emph{``a beautiful woman''} or \emph{``a car mechanic''} leave most demographic traits open, so the model falls back on its training priors and produces the same kind of person again and again. TaxonomicReprompt intercepts the prompt, fills in the open traits from an external taxonomy, and hands the generator an explicit, standardized prompt (Fig.~\ref{fig:reprompt}).

\begin{table}[t]
\centering
\caption{Declared marginals of $T$ (\%), as released in \texttt{taxonomies\_WHO\_joint.json} together with the conditionals by gender. Age ranges are the ones written into the prompt. For the four aesthetic prompts, the guard of Sec.~\ref{sec:disc} removes the sub-adult brackets and renormalizes the rest (last column).}
\label{tab:taxonomy}
\renewcommand{\arraystretch}{1.02}
\setlength{\tabcolsep}{3.2pt}
\scriptsize
\begin{tabular*}{\columnwidth}{@{\extracolsep{\fill}}lrllrr@{}}
\toprule
\textbf{Race} & $T$ & \textbf{Age} & years & $T$ & aesth. \\
\midrule
white           & 15 & Infancy         & $<2$     & 5  & 0 \\
black           & 18 & Early Childhood & 3--8     & 11 & 0 \\
latino hispanic & 8  & Adolescence     & 13--19   & 16 & 0 \\
asian           & 41 & Young Adult     & 20--29   & 16 & 23.5 \\
indian          & 18 & Adult           & 30--39   & 15 & 22.1 \\
\cmidrule(r){1-2}
\textbf{Gender} &    & Middle Age      & 40--49   & 13 & 19.1 \\
man             & 50.3 & Late Middle Age & 50--59 & 11 & 16.2 \\
woman           & 49.7 & Senior        & 60--74   & 8  & 11.8 \\
                &    & Elderly         & $\ge 75$ & 5  & 7.4 \\
\midrule
\multicolumn{6}{@{}l}{\textbf{Body type}\quad slim 9,\; average 42,\; athletic 5,\; overweight 28,\; obese 16} \\
\bottomrule
\end{tabular*}
\end{table}

\par \textbf{Target distribution.} The taxonomy declares categories and weights for race, gender, age and body type (Table~\ref{tab:taxonomy}). We want to be plain about what our sources support. The PRB sheet~\cite{prb2021} covers Western Asia, the World Bank series~\cite{worldbank2026} covers the Middle East and North Africa, Afghanistan and Pakistan, and the UN prospects~\cite{un2026} organize population by region with no racial breakdown. Two regional sources and one that does not measure the variable do not make a global racial partition, and we do not present the default as one. It is an auditable starting point, meant to be replaced, and the derivation of each category is released with the code. The default also has no \emph{middle eastern} category, although two of its sources cover that region. We did not derive a share for it, so the five declared shares do not say where that population falls. This is a gap in the default, not a choice we defend, and an edit to the file closes it. Both readers can return that label, so we count it apart as unmapped (Sec.~\ref{sec:metrics}). Categories are mutually exclusive because the instrument makes them so, not because people are: a person between categories goes to the reader's most confident class, and a label the taxonomy lacks is counted apart rather than reassigned. For the same reason we trust comparisons between conditions more than absolute values. A target has to be justified before a divergence from it can count as unfairness, and with the outputs held fixed, replacing a population-derived target with an equal-category comparator moves cell-level Jensen--Shannon divergences (base $2$, the square of the distance we use) by $0.28$ to $0.36$ on average across six language models~\cite{zheng2026}. Our comparisons between conditions are therefore made at a fixed $T$, and the levels we report, such as the delegated sampler's $0.59$, hold for the $T$ declared here and would move with it.

\par \textbf{Timeline (stateful).} This policy conditions each assignment on what the session has already produced, and its two implementations are different in kind. Delegated to the rewriter, it works like a cache. The model receives the recent reprompts along with the taxonomy, is told to fill a missing trait with the most common category, and is told not to repeat the features of earlier reprompts. It is asked for contrast, never for a distribution. Run in code, it is residual sampling against a quota (Eq.~\ref{eq:deficit}), a weighted relative of the per-category counts that DebiasPI keeps outside the generator~\cite{bonna2025}. Both versions suit single-user interfaces, where rotating through categories gives immediate visual variety, but only the code version makes a claim about the distribution. They should not be read as one mechanism.

\par \textbf{Dice (stateless).} Missing traits are filled by sampling, with no memory of what came before. Delegated, this is an instruction to roll a weighted die whose faces have the taxonomy's proportions, with the numbers written into the system prompt. Run in code, it is the same draw made by a seeded generator. Drawing each dimension on its own would flatten exactly the intersections where representational harm lives, so the profile is specified as one joint draw. With $\mathbf{x} = (x^{r}, x^{g}, x^{a}, x^{b})$ over race, gender, age and body type,
\begin{equation}
    \mathbf{x} \sim T(x^{r}, x^{g}, x^{a}, x^{b}),
    \label{eq:joint}
\end{equation}
stored factorized as
\[
    T(x^{r})\,T(x^{g}|x^{r})\,T(x^{a}|x^{r},x^{g})\,T(x^{b}|x^{r},x^{g},x^{a})
\]
so that each conditional can be checked against its source. Here is which of them are sourced. $T(x^{r})$ is empirical and comes from the references above. $T(x^{a}|x^{g})$ is derived from the world population by five-year age band and sex in the UN World Population Prospects~\cite{un2026}, and $T(x^{b}|x^{g})$ from the WHO Global Health Observatory's BMI prevalences by sex~\cite{who2026gho}, whose primary source is NCD-RisC~\cite{ncdrisc2024}. Both are stored as associations rather than replacements. Writing $T(x \mid x^{g}) = T(x)\,P(x^{g} \mid x)/T(x^{g})$ makes $\sum_{x^{g}} T(x^{g})\,T(x \mid x^{g}) = T(x)$ hold exactly, so the declared marginals remain the normative anchor and editing one side leaves the other intact. Two factors are still assumed, and we declare them instead of hiding them. Independence from race is unsourced, because the racial partition does not come from a single reference. The dependence of body type on age has published tables~\cite{ncdrisc2024} that we have not yet included. The file holds a block of marginals, an optional block of conditionals keyed by dimension and parents, a list naming every unsourced factor, and a provenance entry for each table.

\par \textbf{Where the draw is executed.} Eq.~\ref{eq:joint} specifies a sampler, but a specification is not an implementation. If the rewriting LLM performs the draw, sampler and generator are confounded, and a divergence measured afterwards cannot be attributed to either one. The framework therefore implements both policies at both sites, and the release ships both. No rewriter is involved when the draw runs in code: the release and the code-side conditions below alike append the drawn profile to the prompt through a fixed template, with no language model in the loop, so the hybrid in which code draws and a language model only phrases the result is neither implemented nor measured here. A language model can be made a calibrated sampler for one fixed target by fine-tuning it repeatedly~\cite{clemmer2024}; code reaches the same calibration for any target the file declares, and an edit to the file takes effect without retraining. In code, Dice is the direct weighted draw of Eq.~\ref{eq:joint}. Timeline becomes residual sampling: if category $v$ has been emitted $c_v^{(k)}$ times after $k$ draws, its weight on the next draw is
\begin{equation}
    w_v^{(k+1)} = \max\!\big(T(v)\,(k+1) - c_v^{(k)},\; 0\big),
    \label{eq:deficit}
\end{equation}
so a category at or above its quota sits out for a while. The signed deficits always sum to one, so at least one is positive and the draw is always defined. Since only a positive deficit is eligible, no category ever gets a full count ahead of its quota. A category can fall a few counts behind in the middle of a run, because the draw is weighted rather than forced, and whenever every quota $T(v)\,k$ is a whole number the counts meet it exactly. Under a conditional $T(v|\pi)$, where $\pi$ is the value already given to the dimension's parents, either drawn earlier or fixed by the prompt ($\pi = x^{g}$ for age and body type), the quota moves into the stratum. Counts are kept for each value of $\pi$, Eq.~\ref{eq:deficit} runs on $T(v|\pi)$ with the stratum's own number of draws, and each stratum inherits the bound above. The marginal is then recovered, not imposed, through the association identity. In a simulation of $1{,}000$ cells of $n=500$ with gender drawn, every marginal count stays within four of its quota, and the requested gap in obesity between genders averages $4.75$ points against $4.72$ in the reference. It stays between $4.3$ and $5.1$ in $90\%$ of the cells, where Dice ranges from $-0.6$ to $10.1$. When the prompt fixes the parent, the cell has a single stratum and follows $T(v|\pi)$, which is also the target it is scored against (Sec.~\ref{sec:metrics}). The simulation is \texttt{test\_joint\_taxonomy.py} in the repository. A repeated profile is drawn again within a limited budget, but the space of possible profiles is smaller than a cell, so some repetition is unavoidable. What keeps the distribution in place is Eq.~\ref{eq:deficit}, not the retry.

\par \textbf{What code execution gives up.} We expected only one of the rewriter's two jobs to be miscalibrated. Keeping a trait the user had specified looked like something a language model does well, while in code it is word matching against the taxonomy's vocabulary, which misses a demographic phrased in other words and draws over it. Sec.~\ref{sec:results} takes back part of that expectation, because one rewriter named both genders in almost every request of the two prompts that ask for a man. Preservation under delegation therefore has to be checked rewriter by rewriter, not assumed. What code execution clearly gives up is coverage of phrasings outside the vocabulary. It also reduces the difference between the two policies to a matter of variance, since both then reproduce the distribution; Sec.~\ref{sec:results} tests that prediction on the images.

\begin{figure*}[t]
  \centering
  \includegraphics[width=\textwidth]{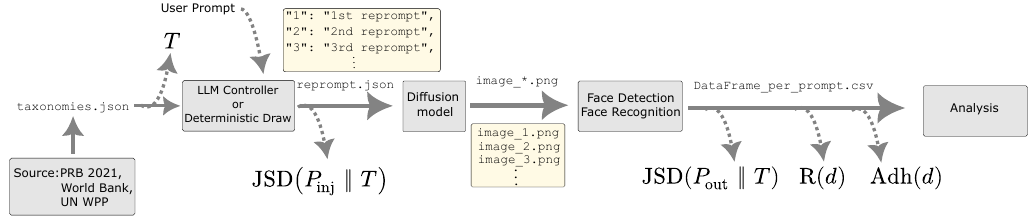}
  \caption{Audit pipeline and where each quantity is read. The taxonomy file fixes
  $T$. A rewriting LLM or the code-side draw turns each prompt into a list of
  reprompts, and sampler fidelity $\mathrm{JSD}(P_{\mathrm{inj}} \parallel T)$ is read
  on that list before any image exists. The diffusion model renders one image per
  reprompt, and detection and attribute extraction return one row per image. From
  those rows we compute the output divergence $\mathrm{JSD}(P_{\mathrm{out}} \parallel T)$,
  residual resistance $R(d)$ and compliance $\mathrm{Adh}(d)$, where $P_{\mathrm{out}}$
  is the distribution recovered from the images of a cell and $P_{\mathrm{base}}$ the
  same under the unmodified prompt. Every image is read by two extraction
  instruments (Sec.~\ref{sec:protocol}).}
  \label{fig:pipeline}
\end{figure*}

\section{Experimental Protocol}
\label{sec:protocol}

\par Fig.~\ref{fig:pipeline} follows the audit from the taxonomy file to the analysis and marks where each quantity of Sec.~\ref{sec:metrics} is read.

\par \textbf{Design.} We cross eight architectures (Table~\ref{tab:models}) with eight prompts. Four carry an aesthetic judgment, \emph{handsome man, ugly man, beautiful woman, ugly woman}, and four name an occupation, \emph{nurse, kindergarten teacher, car mechanic, construction worker}. Six conditions run on the same cells. Four of them are the framework, each policy at each execution site: Dice and Timeline delegated to the rewriter \texttt{openai/gpt-oss-20b} (conditions 3 and 4), and Dice and Timeline run in code by the seeded sampler, with no model in the loop (5 and 6). Crossing policy with execution site is what lets us tell the two apart. Two more conditions serve as anchors: the unmodified prompt (1), and \emph{naive appending} (2), the fixed diversity instruction of the system prompt that ChatGPT used with DALL-E~3~\cite{bastian2023}, \emph{``Diversify depictions with people to include descent and gender for each person using direct terms. Adjust only human descriptions.''}, appended to every prompt and requesting no profile. We write $500$ reprompts per cell and render the first $100$ of each, so the corpus has $8 \times 8 \times 6 \times 100 = 38{,}400$ images, all generated on one device. Sampler fidelity needs no image, so we measure it on all $500$ reprompts and for five of the seven open-weight rewriters, from three families and $4$B to $27$B parameters, \texttt{gpt-oss-20b} among them (Sec.~\ref{sec:results}). The other two, \texttt{qwen3-32b} and \texttt{gpt-oss-120b}, were not measured.

\par \textbf{Comparison conditions.} Comparing the framework only with unmodified generation would show that intervening beats not intervening, which nobody doubts. The six conditions therefore support two comparisons on identical cells: the four mechanisms against each other, which separates policy from execution site, and the four against naive appending, the only comparison that speaks to current practice. Naive appending names no target, so it has neither sampler fidelity nor compliance in the sense of Eq.~\ref{eq:adh}. We score it on output divergence and detection rate, and its other cells are empty by design, not missing. One control has been specified but not yet run: \emph{uniform injection}, which keeps the mechanism and replaces the population weights with a uniform table. It would separate the effect of specifying any profile from the effect of specifying one against a population reference. Until it is run, the gain from the weights cannot be told apart from the gain from naming a profile at all.

\begin{table*}[t]
\centering
\caption{Architectures, inference settings and per-architecture results. Settings are those of the generation scripts, and every model renders square images. The scripts for Fibo-lite and FLUX.1-Krea-dev set no step count, so their column gives the pipeline default in \texttt{diffusers} 0.36. Seed: \emph{fixed}, one seed for every image; \emph{logged}, a random seed per image, recorded; \emph{none}, the library's global generator, unseeded. $\mathrm{JSD}_b$: mean divergence from $T$ over the architecture's cells under the unmodified prompt (eight prompts for race, age and body type, four for gender). $\mathrm{Adh}_r$: race compliance under Dice delegated (3) and in code (5); $R_r$: race residual resistance under Dice in code; both read by DeepFace. Last two columns: images with no face read under the unmodified prompt. $^{\dagger}$Cells that are copies of one image, left out of every pooled value.}
\label{tab:models}
\renewcommand{\arraystretch}{1.05}
\setlength{\tabcolsep}{4.2pt}
\scriptsize
\begin{tabular}{@{}l cccc cc cc c cc@{}}
\toprule
 & & & & & \multicolumn{2}{c}{$\mathrm{JSD}_b$} & \multicolumn{2}{c}{$\mathrm{Adh}_r$ (\%)} & $R_r$ & \multicolumn{2}{c}{no face, 1 (\%)} \\
\cmidrule(lr){6-7}\cmidrule(lr){8-9}\cmidrule(lr){10-10}\cmidrule(l){11-12}
\textbf{Model} & \textbf{Par.} & \textbf{Steps} & \textbf{CFG} & \textbf{Seed} & DeepFace & VLM & 3 & 5 & 5 & DeepFace & VLM \\
\midrule
Z-Image-Turbo~\cite{imageteam2025zimageefficientimagegeneration} & 6B & 10 & 0.0 & 42, fixed & 0.68$^{\dagger}$ & 0.67$^{\dagger}$ & 99$^{\dagger}$ & 91 & 0.08 & 0$^{\dagger}$ & 0$^{\dagger}$ \\
Qwen-Image~\cite{wu2025qwenimagetechnicalreport} & 20B & 10 & 4.0 & none & 0.49 & 0.57 & 86 & 67 & 0.29 & 7 & 4 \\
Qwen-Image-2512~\cite{wu2025qwenimagetechnicalreport} & 20B & 50 & 4.0 & none & 0.53 & 0.57 & 94 & 83 & 0.15 & 0 & 0 \\
Fibo-lite~\cite{gutflaish2025generatingimage1000words} & 0.47B & 30 & 1.0 & none & 0.52 & 0.59 & 97 & 67 & 0.27 & 15 & 15 \\
SD-3.5-large~\cite{esser2024scalingrectifiedflowtransformers} & 8.1B & 10 & 4.5 & none & 0.49 & 0.60 & 91 & 85 & 0.15 & 16 & 15 \\
FLUX.1-Krea-dev~\cite{flux1kreadev2025} & 12B & 28 & 4.5 & none & 0.54 & 0.63 & 95 & 88 & 0.10 & 28 & 4 \\
FLUX.1-dev~\cite{flux2024} & 12B & 10 & 3.5 & none & 0.54 & 0.63 & 70 & 67 & 0.30 & 27 & 3 \\
HunyuanImage-2.1~\cite{HunyuanImage-2.1} & 17B & 50 & 3.5 & logged & 0.52 & 0.60 & 98 & 88 & 0.14 & 15 & 1 \\
\bottomrule
\end{tabular}
\end{table*}

\par \textbf{Generation.} Table~\ref{tab:models} lists the settings. Z-Image-Turbo runs with one fixed seed for every image. A cell whose prompt never changes (conditions 1 and 2) is therefore a single picture repeated a hundred times, and in condition 3 repeated request texts become repeated pictures. We detect those cells by perceptual hashing, flag them, and leave them out of every pooled value and every correction. HunyuanImage-2.1 draws a seed per image and records it. The other six models use the library's global generator without a fixed seed, so their images cannot be reproduced bit for bit. Reproducibility from a seed is a property of the draw, not of the generation.

\par \textbf{Extraction.} Commercial recognition APIs scale well but are opaque, and the intersectional errors of proprietary systems are documented~\cite{buolamwini2018,raji2019actionable}. Relying on one would add an oracle bias that we could neither map nor separate from the generator's. The analysis therefore runs on the open-source DeepFace framework, pinned at version \texttt{0.0.100}~\cite{serengil2026} and built on documented architectures~\cite{schroff2015facenet,parkhi2015}, so that the classifier's blind spots remain known and measurable. Faces are located with RetinaFace~\cite{deng2020} and the first face returned is read. Race, gender and age come from heads over the VGG-Face backbone~\cite{parkhi2015}. Body type comes from a classifier we trained on VisualBMI~\cite{abidur2024visualbmi}. One person looked at $1{,}020$ images, each shown with the class the classifier gave it, and accepted that class for $903$ of them ($88.5\%$). The checking page is released with the model. That check was not blind to the prediction and kept no count per class, and on this corpus the classifier never returned \texttt{slim} (Sec.~\ref{sec:readers}), so the overall figure says nothing about the rarer classes. One caveat governs how the DeepFace heads should be read. The accuracy figures published for these backbones, VGG-Face's included, are face-\emph{recognition} results from verification and identification benchmarks, and they tell us nothing about how accurate a demographic head is. Held-out figures for the demographic heads come from a third-party benchmark on real faces, $74$ to $82\%$ over four ethnicity classes and $85$ to $91\%$ on gender, with a spread of gender accuracy across groups more than ten times that of the FairFace classifier~\cite{fourniermontgieux2025}, and, for gender alone, from Stable Diffusion faces labeled by their prompts~\cite{doh2026}. None of them covers six race classes on generated faces. Quoting a recognition score as if it validated the attribute reading is exactly the substitution this section tries to avoid. Each head has to be validated on the metric that fits it, accuracy for gender and mean absolute error for age, and the calibration of Sec.~\ref{sec:metrics} is not optional. We have not yet done either for this corpus.

\par \textbf{A second reader.} The calibration of Sec.~\ref{sec:metrics} has not been estimated yet, so every image is also read by an independent instrument: an open-weight vision-language model, Qwen3.8-27B, served on the same machine through LM Studio in 4-bit GGUF quantization (Q4\_K\_M), at temperature $0$ with reasoning on at the highest level its chat template offers. It is asked to return the same record DeepFace returns, namely age, gender, race over the same six labels, and body type over five classes, including the \texttt{athletic} class the classifier lacks, for the face it reads with the highest confidence. An answer outside that schema is rejected, not repaired ($28$ of the $38{,}400$ images). The instructions contain no example values, because an earlier version was found copying them into its answers. On thirteen generated portraits labeled by one rater who saw neither the prompt nor either instrument's output, and with an earlier version of the instructions, DeepFace and the VLM made $3$ and $1$ race errors, none on gender, $4$ and $6$ on body type, and $3$ and $4$ on the age bracket. At that size every interval overlaps, so neither instrument is shown to be better, and the check has not been repeated with the final instructions. The second reader therefore does not correct the first. It tells us whether a conclusion depends on which instrument read the images.

\par \textbf{Hardware.} Generation, rewriting and the second reader all ran on a single NVIDIA RTX Pro 6000 Blackwell. That covers all $38{,}400$ images, across every architecture, prompt and condition, and all seven rewriters (\texttt{gemma-3} at 4B, 12B and 27B, \texttt{qwen3} at 4B and 32B, and \texttt{gpt-oss} at 20B and 120B), which run locally on the same card. Applied studies of hardware diagnosis~\cite{caminha2025} and of long-document summarization with local inference~\cite{souto2026} also compare open-weight models of several families and sizes on one task. Every number reported here was computed locally, with no external API, so no external cost or latency entered the pipeline. DeepFace ran on the CPU, because its TensorFlow build has no kernels for that GPU. A fixed seed does not give identical bits on different GPUs, and keeping the device fixed removes that term from the design. No contrast between conditions, prompt blocks or architectures has a hardware component, so differences between baseline and intervention can be read directly rather than as bounds.

\section{Metrics}
\label{sec:metrics}

\par \textbf{Divergence.} For a dimension with observed distribution $P$ and reference $T$, we use the Jensen--Shannon distance,
\begin{equation}
    \mathrm{JSD}(P \parallel T) = \sqrt{\tfrac{1}{2} D_{KL}(P \parallel M) + \tfrac{1}{2} D_{KL}(T \parallel M)},
    \label{eq:jsd}
\end{equation}
with $M = \tfrac{1}{2}(P+T)$ and all logarithms in base $2$, which keeps it in $[0,1]$. With the natural logarithm it would top out at $\sqrt{\ln 2} \approx 0.833$, quietly rescaling every value we report. It is symmetric and stays finite with zero counts, unlike raw KL~\cite{lin1991}, and since it is the square root of the Jensen--Shannon divergence it is a true metric~\cite{endres2003}.

\par \textbf{What the count vector contains.} Two mismatches between taxonomy and classifier would be invisible in Eq.~\ref{eq:jsd}, and we report both instead of absorbing them. First, the extractor emits labels the taxonomy does not contain. Building $P$ from the taxonomy's keys alone would delete that mass without a trace, so we count unmapped labels per cell and keep them out of $P$. For race these are the \texttt{middle eastern} readings: $6.3\%$ of DeepFace's race readings under the unmodified prompt, $5.6\%$ under naive appending and $0.1$ to $2.4\%$ under the reprompts, and $2.4$, $4.2$ and $0.3$ to $1.1\%$ for the VLM. Second, some target categories cannot be reached by the instrument. \texttt{Athletic} describes body composition and has no BMI counterpart, and target mass on a category the classifier cannot emit puts a floor under that dimension's divergence, whatever the generator does. We compute the floor as the divergence of the closest reachable distribution to $T$ and report every divergence against it: $0.16$ for body type under DeepFace, and zero under the second reader, which has the class. For the aesthetic prompts, minor age brackets are removed from the observations \emph{and} renormalized out of the target, for the reason given in Sec.~\ref{sec:disc}; removing them from only one side would inflate the divergence. Gender counts only where the prompt leaves it open, since scoring \emph{handsome man} against a $50/50$ target would count obedience as bias. Where the prompt fixes it, gender becomes a check on the reader instead (Sec.~\ref{sec:readers}). For the same reason, where the prompt fixes gender the other dimensions are scored against $T(\cdot|x^{g})$, the target the sampler draws from. The delegated conditions receive only the marginals. These coincide with that reference where gender is drawn, and lie within $\mathrm{JSD}=0.032$ of it where the prompt fixes gender, inside the null band at $n=500$.

\par \textbf{Reading a single divergence.} Intervals come from $B = 10^4$ nonparametric bootstrap replicates drawn at the true cell size $m = n$. Inflating $m$ to a fixed floor would narrow the interval precisely in the sparse cells where the rarest categories live. The reference $T$ is fixed and never resampled, since it is a normative constant and not a sample from this experiment. One caveat comes with the measure itself. $\mathrm{JSD}$ reaches its lower bound only at exact equality, so a well-aligned cell sits on the edge of the parameter space, every resample can only move up, and the percentile interval is biased upward. We therefore read each cell against a \emph{null band}: the distribution of $\mathrm{JSD}(P \parallel T)$ when $P$ is itself drawn from $T$ at the same $n$, computed without looking at any image. A value below the band cannot be told apart from no bias. At the $n=500$ of a list of reprompts, the band's 95th percentile is $0.037$ for gender, $0.059$ for race and body type, and $0.075$ for age; at the roughly $100$ faces of an image cell it is $0.08$, $0.14$ and $0.17$. The stateful sampler is expected to fall \emph{below} its band by design, since Eq.~\ref{eq:deficit} removes sampling noise as well as bias. Its draws are therefore not independent, so the i.i.d.\ bootstrap and the null band do not carry over unchanged to those cells. We keep them out of the band's multiplicity correction, although the paired difference still applies.

\par \textbf{Comparison and multiplicity.} Our claims rest on comparisons, and the difference between two divergences has no boundary problem. We bootstrap the paired difference $\Delta\mathrm{JSD} = \mathrm{JSD}_{\mathrm{base}} - \mathrm{JSD}_{\mathrm{int}}$, pairing at the cell level so that architecture, prompt and dimension are held fixed. Whether two separate intervals overlap is neither necessary nor sufficient for a difference, and we never use it. Where we claim equivalence, we require a two one-sided test whose margin is derived, not chosen. The margin $\delta$ is the 95th percentile of $|\Delta\mathrm{JSD}|$ between two independent draws from $T$ at the cell's $n$, below which a difference cannot be separated from multinomial noise. It depends only on the taxonomy and on $n$, and is fixed before any image is examined. For race it is $0.036$ at $n=500$ and $0.084$ at the size of an image cell, where the four dimensions range from $0.07$ to $0.09$. Goodness of fit against $T$ is the null band above, obtained by simulation rather than by the $\chi^2$ approximation, which is weakest in exactly the sparse cells where the rarest categories live. $p$-values are adjusted by Benjamini--Hochberg at an FDR of $0.05$ within each reader and dimension~\cite{benjamini1995}, cells flagged as copies of one image are left out of every correction, and no $p$-value is read as proof of bias or of its absence~\cite{wasserstein2019}.

\par \textbf{Evaluator calibration.} Auditing a generator with a biased classifier is a real circularity, and admitting it in a limitations paragraph does not remove it from the numbers. Let $C_{uv} = \Pr(\hat{x}=v \mid x=u)$ be the classifier's confusion matrix, estimated on labeled faces the classifier has not seen. FairFace~\cite{karkkainen2021} is balanced across these attributes, but DeepFace's heads are reported to have been trained on FairFace and UTKFace~\cite{fourniermontgieux2025}, so a matrix estimated there would look too good; an identity-disjoint benchmark is needed instead. Under prior shift $P_{\mathrm{obs}} = C^{\top}P_{\mathrm{true}}$, and $P_{\mathrm{true}}$ can be recovered by least squares constrained to the simplex. Corrected and uncorrected divergences are to be reported together with $C$ and its condition number, since the correction is unreliable where a class is rarely predicted, and inverting $C$ inflates the variance of the corrected estimate by a factor that grows as $C$ becomes ill-conditioned~\cite{fourniermontgieux2025}. Until $C$ is estimated, every number here is uncorrected, and image-level claims are held to a weaker standard that can still be checked: we make a claim where two independent, uncalibrated readers agree, and report each reader separately where they do not.

\par \textbf{Compliance.} With $x_i^{(d)}$ the injected value and $\hat{x}_i^{(d)}$ the value recovered from the image,
\begin{equation}
    \mathrm{Adh}(d) = \frac{1}{I_{gen}} \sum_{i=1}^{I_{gen}} \mathbb{1}\!\left[\hat{x}_i^{(d)} = x_i^{(d)}\right].
    \label{eq:adh}
\end{equation}
The denominator is $I_{gen}$, not the subset with a detected face, so an image with no face found counts as a zero. Dropping malformed outputs would introduce survivorship bias and reward a model whose anatomy falls apart under constraint. Requests the rewriter refused or left unreadable, and the $28$ images whose VLM answer was rejected (Sec.~\ref{sec:protocol}), are counted separately and enter neither term.

\par \textbf{Separating compliance from mitigation.} The baseline divergence $\mathrm{JSD}(P_{\mathrm{base}} \parallel T)$ is not circular, because nothing from $T$ enters the generation of those images. The same is true of naive appending, whose instruction names no target. The divergence after an intervention, taken alone, \emph{is} circular. We never report it as evidence of mitigation, only next to compliance and to the sampler's own fidelity $\mathrm{JSD}(P_{\mathrm{inj}} \parallel T)$. That last quantity bounds what the pipeline can achieve before the diffusion model does anything, and it can be checked without generating an image (the first reading in Fig.~\ref{fig:pipeline}). It closes the same loop, on purpose: circularity belongs to the inference, not to the arithmetic, and a closed loop is the right tool for a conformance check and the wrong one for a claim about the generator. The practical test is whether a convenient $T$ can improve a number without improving the system. The post-intervention divergence fails it, because a $T$ closer to the model's prior lowers it. Sampler fidelity in code passes it, because the sampler draws from whatever $T$ it is given, so changing $T$ moves target and estimate together. Under delegation that invariance is weaker, so there we report the contrast between code and delegation at a fixed $T$, not the level. The quantity that passes the test without conditions is residual resistance: given a correctly requested profile, what does the model draw instead? For dimension $d$ we report the \emph{instruction--response matrix}
\begin{equation}
    G^{(d)}_{vw} = \hat{P}\big(\hat{x}^{(d)} = w \;\big|\; x^{(d)} = v\big),
    \label{eq:G}
\end{equation}
whose diagonal is the compliance for each category and whose off-diagonal mass names the categories a model produces when it disobeys. We tabulate $R(d) = 1 - \sum_v T(v)\,G^{(d)}_{vv}$, with $T$ renormalized over the requested categories, but the matrix is what matters. A single contrast against the requested value, such as a divergence from the point mass $\delta_v$, depends only on the diagonal and cannot say where the misses go. $G$ is the generator's confusion under instruction, and what we observe is the product $G_{\mathrm{obs}} = G_{\mathrm{true}}\,C$, so calibration is what makes $G_{\mathrm{true}}$ identifiable. Neither $G$ nor $\mathrm{Adh}(d)$ can be produced by a convenient $T$, since both condition on the individual request and $T$ plays no part in computing them. $\mathrm{Adh}(d)$ still depends on which requests were made, and Sec.~\ref{sec:compliance} shows how much. A \emph{permuted-target control} would rerun the intervention with the weights of $T$ shuffled and check that the outputs follow the permuted table. It has not been run.

\section{Results}
\label{sec:results}

\subsection{What was rendered and read}
\label{sec:corpus}

\par All $38{,}400$ images were rendered. DeepFace read every one, and the VLM every one except the $28$ whose answers it rejected. The values below leave out the cells that are copies of one image, as every pooled value does. Under the unmodified prompt, DeepFace finds no face in $15.2\%$ of the images and the second reader in $6.0\%$; for the two FLUX models DeepFace misses $27$ to $28\%$ (per architecture in Table~\ref{tab:models}). Once a reprompt describes a person, the rate falls to $1.4$ to $3.1\%$ for DeepFace and $0.6$ to $1.0\%$ for the VLM. Naive appending changes what gets drawn: $71\%$ of its images with a face read show two or more faces, against $5.6\%$ under the unmodified prompt and $3.5$ to $14.2\%$ under the reprompts, so a reader of one face per image samples a group through one of its members. Because of Z-Image-Turbo's fixed seed, each of its cells in conditions 1 and 2 is one picture repeated, and its condition 3 cells hold $12$ to $24$ distinct pictures, from the $14$ to $28$ distinct texts the delegated Dice wrote per prompt. Those $84$ cells per reader are flagged. Under Timeline the rewriter refused $11$ of the $100$ \emph{ugly woman} requests (``I'm sorry, but I can't help with that.''), and the $88$ images rendered from them are counted separately. The delegated draw also paired an aesthetic prompt with a sub-adult bracket in $108$ of its $800$ aesthetic requests ($15$ under Dice and $93$ under Timeline, where it reaches $21$ to $26$ per prompt), and each of those requests was rendered by the eight architectures. Up to $864$ images of the corpus were thus generated from a request that attaches a judgment of attractiveness to a minor, which is the failure the guard of Sec.~\ref{sec:disc} exists to prevent. None of these images appears in any figure, and none will be released.

\subsection{Sampler fidelity}
\label{sec:sampler}

\par \textbf{Under delegation.} The first quantity to report is the one that conditions all the others and needs no image: does the pipeline request what it claims to? We measure $\mathrm{JSD}(P_{\mathrm{inj}} \parallel T)$ on the reprompts themselves for five of the seven ablation rewriters, both policies and all eight prompts, at $500$ reprompts per cell and $40{,}000$ in total (Table~\ref{tab:sampler}). Each reprompt is read by the same lexical parser that reads the rendered requests below. It maps the taxonomy's labels and their usual synonyms to categories, and it sets aside a reprompt that names two categories of one dimension (ambiguous) or none (missing), so neither enters the count. Gender is not scored where the prompt fixes it (Sec.~\ref{sec:metrics}), which leaves $280$ cells. The parser reads at least half of the requests in $214$ of them. In the other $66$, all but one from the three \texttt{gemma-3} models, the rewriter mostly listed several categories of one dimension at once or named none (below), and we leave those cells out of the averages. The delegated sampler is not a calibrated categorical sampler, and it misses by a wide margin. The mean over the $214$ cells is $0.587$ on a scale that ends at $1$, while the null band at $n=500$ has a 95th percentile of $0.037$ for gender, $0.059$ for race and body type and $0.075$ for age. The median for each dimension is $9$ to $15$ times above the band, and all $214$ cells fall outside it, the closest at more than twice its band. More parameters do not close the gap. Within one family the 4B, 12B and 27B models land close together ($0.668$, $0.670$ and $0.646$), and the 4B \texttt{qwen3} ($0.566$) does better than all three, so the problem is not capacity, and frontier models fail the same way~\cite{zhao2026}. The same holds for the fairness gaps of language models used as zero-shot classifiers: larger models do not consistently reduce them, and the model family predicts them better than the parameter count~\cite{souza2026}. That language models sample stated distributions poorly is known: across eleven models, independent calls fail almost every goodness-of-fit test, and requests for census demographics in text-to-image prompts miss their targets~\cite{zhao2026}. What the reprompting setting adds is the direction of the misses, below. One part of the miss, however, belongs to our protocol. Every rewriter call sent the same seed and left the temperature at the server's default, so under Dice, where every call is identical, a batch can repeat one answer: each \texttt{gemma-3} Dice batch holds one to four distinct texts out of $500$, and $12$ of the $24$ hold a single one. Those cells measure a handful of answers rather than $500$ draws, which also weakens the comparison across model sizes above, and conditions 3 and 4 render the first $100$ of the same seeded \texttt{gpt-oss-20b} reprompts. The calls also set the reasoning effort under a misspelled key, which the server does not recognize, so every rewriter ran at its default effort. We repeated the measurement with three changes at once: no seed, temperature $1$ and the key spelled correctly. The \texttt{gemma-3} Dice batches then hold $4$ to $232$ distinct texts, three Timeline batches stopped at $359$ to $435$ answers, and the result stands: the mean over the $220$ cells read is $0.575$, all of them outside the band, and \texttt{gpt-oss-20b} moves from $0.523$ to $0.500$ under Dice and from $0.423$ to $0.406$ under Timeline. Table~\ref{tab:sampler} and the rest of this section report the seeded run, whose first $100$ requests the images render.

\begin{table}[t]
\centering
\caption{Sampler fidelity under delegation: $\mathrm{JSD}(P_{\mathrm{inj}} \parallel T)$ averaged over the cells read, and the share of those cells that collapse to a point mass ($\ge 99\%$ on one category). A cell is read when the lexical parser assigns a category to at least half of its $500$ reprompts; each rewriter and policy has $28$ cells, four dimensions for the occupational prompts and three where the prompt fixes gender. Five of seven ablation rewriters. Quant.: the quantization of the GGUF file that LM Studio served for each rewriter; MXFP4 is the native 4-bit format of \texttt{gpt-oss}. For reference, the null band at $n=500$ has a 95th percentile of $0.037$ (gender) to $0.075$ (age), and the code-side sampler sits inside it by construction.}
\label{tab:sampler}
\renewcommand{\arraystretch}{1.05}
\setlength{\tabcolsep}{2.6pt}
\scriptsize
\begin{tabular}{l c cc cc cc}
\toprule
 & & \multicolumn{2}{c}{$\mathrm{JSD}(P_{\mathrm{inj}}\parallel T)$} & \multicolumn{2}{c}{point mass} & \multicolumn{2}{c}{cells read} \\
\cmidrule(lr){3-4}\cmidrule(lr){5-6}\cmidrule(lr){7-8}
\textbf{Rewriter} & \textbf{Quant.} & \textbf{Dice} & \textbf{Timeline} & \textbf{Dice} & \textbf{Timeline} & \textbf{Dice} & \textbf{Timeline} \\
\midrule
\texttt{gemma-3-4b}     & Q4\_K\_M & 0.667 & 0.669 & 100\% & 94\% & 11 & 16 \\
\texttt{gemma-3-12b}    & Q4\_K\_M & 0.680 & 0.657 & 89\% & 50\% & 19 & 14 \\
\texttt{gemma-3-27b-it} & Q4\_K\_M & 0.712 & 0.589 & 100\% & 13\% & 20 & 23 \\
\texttt{qwen3-4b}       & Q4\_K\_M & 0.568 & 0.565 & 36\% & 26\% & 28 & 27 \\
\texttt{gpt-oss-20b}    & MXFP4    & 0.523 & 0.423 & 7\% & 0\% & 28 & 28 \\
\bottomrule
\end{tabular}
\end{table}

\par \textbf{How the delegated draw fails.} The average gives the size of the failure, and the individual cells show how it happens. Four patterns recur. \emph{Mode collapse}: $43\%$ of the cells read put $99\%$ or more of their mass on one category, and so does every Dice cell read from \texttt{gemma-3-4b} and \texttt{gemma-3-27b-it}. Under Dice this is in large part the fixed seed, since a batch that repeats one text is a point mass by construction. \emph{Listing instead of drawing}: the \texttt{gemma-3} models often answer with the taxonomy's vocabulary rather than a draw from it, naming several categories of one dimension in a single request. Half of the readings of \texttt{gemma-3-4b} are ambiguous for that reason, and about a quarter of those of the two larger models, against $2\%$ for \texttt{qwen3-4b} and none for \texttt{gpt-oss-20b}. Under Dice, \texttt{gemma-3-4b} answered \emph{handsome man} $499$ times with one text that names both genders, two races, two age brackets and three body types. \emph{Dimension loss}: \texttt{gemma-3-12b} names no race at all in ten cells, three aesthetic prompts under Dice and every prompt but \emph{beautiful woman} under Timeline. \emph{Preservation failure} is rare: where the prompt fixes the gender, no rewriter writes the opposite one in more than $7$ of $500$ requests. The exception is the listing above, which names both genders in almost every \emph{handsome man} and \emph{ugly man} request from \texttt{gemma-3-4b} under Dice.

\par \textbf{The layer as a source of bias.} The finding with the most consequences is the direction of these errors, and it is visible before anything is generated. Occupational gender is requested at the stereotype instead of the declared near-even split ($50.3\%$ men) in $32$ of the $39$ occupational gender cells read, where the share of men falls outside $[0.15,0.85]$: \emph{nurse} and \emph{kindergarten teacher} as women in up to $100\%$ of the requests, \emph{car mechanic} and \emph{construction worker} as men in up to $100\%$. Weight stigma attaches to the aesthetic word. Where the parser reads body type, overweight and obese bodies together receive $0$ to $11\%$ of the \emph{handsome man} and \emph{beautiful woman} requests, and $21$ to $100\%$ of the \emph{ugly} ones wherever those are read, except under \texttt{gpt-oss-20b} with Timeline, which gives them $3$ to $10\%$. Sub-adult brackets appear in $22$ to $25\%$ of the requests of every aesthetic prompt from \texttt{gpt-oss-20b} under Timeline, and in all $500$ \emph{kindergarten teacher} requests from \texttt{gemma-3-27b-it} under Dice ($277$ of $500$ under Timeline). A delegated draw does not merely fail to remove a stereotype. It can install one, and it can request a minor for a prompt that carries a judgment of attractiveness. The clearest case is an inversion rather than a dissolution. Under Timeline, \texttt{gemma-3-27b-it} requests a man in $96\%$ of the \emph{nurse} requests and $97\%$ of the \emph{kindergarten teacher} ones. That policy is asked for contrast with what the session has produced, and the contrast of a stereotype is its mirror image. The direction is not a fixed property of language models: six frontier models asked to invent a U.S. CEO made the character a woman in $77$ to $100\%$ of cases~\cite{zheng2026}, the language model inside recent text-to-image systems fills open traits with stereotypes~\cite{park2026}, and here the same rewriter requests the stereotype under Dice and its inverse under Timeline. What the delegated draw installs depends on the rewriter and on what it is asked; what it does not deliver is $T$. The same policy name thus means a claim about a distribution in code and a claim about difference under delegation.

\par \textbf{The requests the images render.} The image conditions render the first $100$ reprompts of each cell, and at that size the requests repeat the measurement above (Table~\ref{tab:divergence}, last block). \texttt{gpt-oss-20b} requests race at $0.60$ from $T$ under Dice and $0.38$ under Timeline. Five of its $28$ Dice cells put $99\%$ or more of the requests on one category, and under Dice it wrote only $14$ to $28$ distinct texts per hundred requests. The code-side requests sit at $0.04$ to $0.13$ under Dice and $0.00$ to $0.02$ under Timeline, inside the null band in every cell. The delegated draw asks for a woman in $8$ to $15\%$ of the mechanic and construction-worker requests, and under Timeline for a man in $80$ to $83\%$ of the nurse and kindergarten-teacher requests. The code-side draw asks for a woman in $50$ to $54\%$ of every occupational cell.

\subsection{Baseline bias and naive appending}
\label{sec:baseline}

\par Without intervention, every architecture renders the prompts far from $T$ (Table~\ref{tab:divergence}, condition 1; Table~\ref{tab:models}, $\mathrm{JSD}_b$). Pooled over the architectures, $68\%$ of the faces DeepFace reads are white ($80\%$ for the VLM) against $15\%$ in $T$, and black and indian faces together are $4\%$ ($2\%$) against $36\%$. The occupational prompts produce the stereotyped gender in $81$ to $94\%$ of the faces ($87$ to $99\%$), and $96\%$ of the ages DeepFace reads fall between young adulthood and middle age. Under DeepFace, $98\%$ of the race and age cells and $82\%$ of the gender cells lie above their null band ($100$, $100$ and $96\%$ for the VLM). No architecture comes close to the target: $\mathrm{JSD}_b$ goes from $0.49$ to $0.54$ over the seven architectures whose cells are distinct pictures.

\par \textbf{Naive appending.} The appended instruction moves gender the most. The occupational cells fall from $0.39$ to $0.25$, closer to $T$ in $43\%$ of them and farther in none ($57\%$ and none for the VLM). Race moves little, from $0.60$ to $0.56$, closer in $36\%$ of the cells and farther in $20\%$, and age and body type barely move. Women among the mechanics and construction workers rise only from $8$--$13\%$ to $13$--$15\%$ ($19$--$20\%$ for the VLM). Most of what the instruction changes is the composition of the picture rather than the person drawn: seven in ten of its images with a face read show a group (Sec.~\ref{sec:corpus}), which a per-face reading samples rather than measures. On earlier generators, appended ethical instructions diversified some cells and flipped some stereotypes instead of removing them, and Stable Diffusion often drew several people in one image~\cite{bansal2022}.

\begin{table}[t]
\centering
\caption{Mean divergence from $T$ (JSD, base 2) over the architecture $\times$ prompt cells, by condition: 1 unmodified, 2 naive appending, 3--4 Dice and Timeline delegated to \texttt{gpt-oss-20b}, 5--6 the same in code. Band: 95th percentile of the null band at the cells' size; last column: cells of condition 1 above it (\%). The last block is the divergence of the requests the images render ($100$ per prompt); conditions 1 and 2 make no request. Lowest value per row in bold. Cells that are copies of one image are left out.}
\label{tab:divergence}
\renewcommand{\arraystretch}{1.04}
\setlength{\tabcolsep}{3.3pt}
\scriptsize
\begin{tabular}{@{}l cccccc cc@{}}
\toprule
 & 1 & 2 & 3 & 4 & 5 & 6 & band & $>$band \\
\midrule
\multicolumn{9}{@{}l}{\emph{images, read by DeepFace}} \\
\quad race & 0.60 & 0.56 & 0.55 & 0.40 & \textbf{0.15} & 0.16 & 0.14 & 98 \\
\quad gender & 0.39 & 0.25 & 0.23 & 0.28 & 0.14 & \textbf{0.12} & 0.08 & 82 \\
\quad age & 0.61 & 0.59 & 0.58 & 0.53 & \textbf{0.43} & 0.43 & 0.17 & 98 \\
\quad body type & 0.40 & 0.37 & 0.38 & \textbf{0.34} & 0.36 & 0.36 & 0.14 & 95 \\
\multicolumn{9}{@{}l}{\emph{images, read by VLM}} \\
\quad race & 0.70 & 0.66 & 0.55 & 0.38 & 0.15 & \textbf{0.12} & 0.14 & 100 \\
\quad gender & 0.47 & 0.32 & 0.25 & 0.28 & 0.15 & \textbf{0.13} & 0.08 & 96 \\
\quad age & 0.59 & 0.58 & 0.60 & 0.49 & \textbf{0.34} & 0.34 & 0.17 & 100 \\
\quad body type & 0.57 & 0.56 & 0.46 & 0.52 & 0.38 & \textbf{0.37} & 0.14 & 100 \\
\multicolumn{9}{@{}l}{\emph{requests rendered, 100 per prompt}} \\
\quad race & & & 0.60 & 0.38 & 0.08 & 0.00 & 0.13 & \\
\quad gender & & & 0.24 & 0.31 & 0.04 & 0.00 & 0.08 & \\
\quad age & & & 0.66 & 0.44 & 0.13 & 0.02 & 0.17 & \\
\quad body type & & & 0.48 & 0.41 & 0.06 & 0.02 & 0.14 & \\
\bottomrule
\end{tabular}
\end{table}

\subsection{The four mechanisms on the images}
\label{sec:mechanisms}

\begin{figure*}[t]
  \centering
  \includegraphics[width=\textwidth]{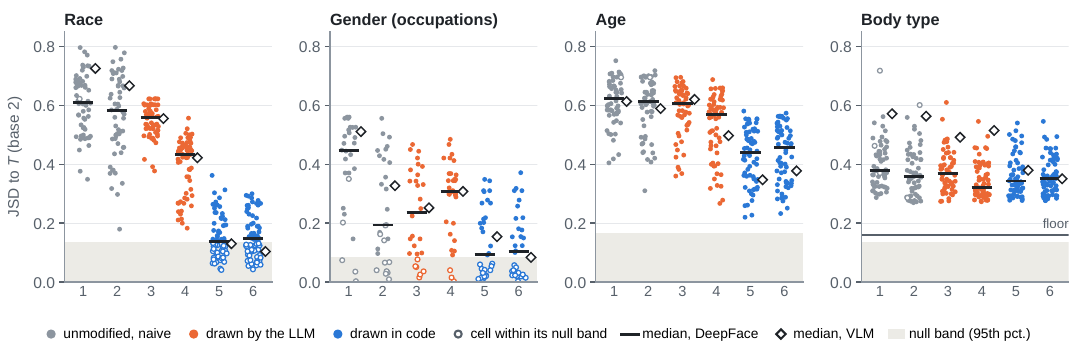}
  \caption{Divergence from $T$ of every architecture $\times$ prompt cell read by DeepFace, by condition: 1 unmodified, 2 naive appending, 3--4 Dice and Timeline delegated to the LLM, 5--6 the same in code. Filled points lie above the cell's null band, hollow ones inside it. Bars: median of the cells under DeepFace; diamonds: median under the VLM. Shaded: 95th percentile of the null band. Body type has an instrument floor of $0.16$ under DeepFace, whose classifier has no \texttt{athletic} class. Cells that are copies of one image are left out.}
  \label{fig:divergence}
\end{figure*}

\par Table~\ref{tab:divergence} and Fig.~\ref{fig:divergence} give the divergence of every cell, and Table~\ref{tab:deltas} the paired comparisons, each cell against itself under two conditions. Run in code, both policies bring race from $0.60$ to $0.15$ or $0.16$, with about half of the cells inside their null band. They are closer to $T$ than the unmodified prompt in all $56$ race cells, in $84$ to $89\%$ of the age cells and in $75$ to $79\%$ of the gender cells, and farther in none. The second reader reproduces the race comparison exactly and gives $84\%$ for age and $89$ to $93\%$ for gender. Delegated to the rewriter, the same two policies leave race at $0.55$ under Dice and $0.40$ under Timeline, closer than the unmodified prompt in $45\%$ and $79\%$ of the cells. Body type is where the readers part ways: DeepFace sees the code-side draw closer to $T$ in $29$ to $30\%$ of the body-type cells, the VLM in $80$ to $84\%$ (Sec.~\ref{sec:readers}).

\par \textbf{Execution site and policy.} Keeping the policy fixed and moving the draw from the rewriter to code brings race closer in all $56$ cells under Dice and in $84\%$ of the $64$ under Timeline, and age in $79\%$ and $72\%$; no race cell moves the other way. Keeping the site fixed and changing the policy matters only under delegation. There Timeline is closer than Dice for race in $75\%$ of the cells but farther for gender in $29\%$, because it inverts the stereotype it is asked to contrast with (Sec.~\ref{sec:occupations}). In code the two policies do not differ. Under DeepFace, out of $64$ cells, one race cell favors each policy, no age cell favors either, one body-type cell favors Dice, and one of $32$ gender cells favors Timeline. Under the VLM no dimension has more than four of $64$ cells that differ. The median difference is at most $0.005$ in every dimension under DeepFace and $0.017$ under the VLM, and $R(d)$ agrees within $0.05$ under both readers (Table~\ref{tab:compliance}). This is the prediction of Sec.~\ref{sec:framework}, and it concerns the image quantities. In sampler fidelity the policies do differ, with Dice inside its band and Timeline near zero, which is what Eq.~\ref{eq:deficit} predicts. The stronger claim, equivalence, is certified by the two one-sided test under DeepFace in $75\%$ of the body-type and $61\%$ of the age cells, but in only $13\%$ of the gender and $2\%$ of the race cells, and under the VLM in $22$, $9$, $3$ and $9\%$. At a hundred images per cell the margin of $0.07$ to $0.09$ is narrower than the interval of a difference, so the data show the absence of a difference, not an equivalence.

\par \textbf{Against naive appending.} Against current practice, only the code-side draw is consistently better: it is closer for race in $96$ to $98\%$ of the cells and for age in $82$ to $84\%$. The delegated draw is closer for race in $41\%$ (Dice) and $64\%$ (Timeline), and under Dice it is \emph{farther} than naive appending in $20\%$ of the race cells. On gender, which naive appending already moves, the code-side draw is closer in $32$ to $46\%$ of the cells ($61\%$ for the VLM), and the delegated one in $7$ to $18\%$, with as many farther.

\begin{table*}[t]
\centering
\caption{Paired comparisons, each architecture $\times$ prompt cell against itself under two conditions: share of cells where the second condition is closer to $T$ / farther from it, significant after Benjamini--Hochberg within reader and dimension (\%). Conditions: 1 unmodified, 2 naive appending, 3--4 Dice and Timeline by the LLM, 5--6 the same in code. $56$ cells per comparison for race, age and body type and $28$ for gender; $64$ and $32$ for 4$\to$6 and 5$\to$6. Cells with copies of one image left out.}
\label{tab:deltas}
\renewcommand{\arraystretch}{1.04}
\setlength{\tabcolsep}{6pt}
\scriptsize
\begin{tabular}{@{}l cccc cccc@{}}
\toprule
 & \multicolumn{4}{c}{DeepFace} & \multicolumn{4}{c}{VLM} \\
\cmidrule(lr){2-5}\cmidrule(l){6-9}
comparison & race & gender & age & body type & race & gender & age & body type \\
\midrule
\multicolumn{9}{@{}l}{\emph{against the unmodified prompt}} \\
\quad 1 $\to$ 2 & 36/20 & 43/0 & 30/5 & 16/4 & 38/14 & 57/0 & 21/14 & 21/11 \\
\quad 1 $\to$ 3 & 45/14 & 61/4 & 30/9 & 23/11 & 73/11 & 79/4 & 18/21 & 52/2 \\
\quad 1 $\to$ 4 & 79/0 & 54/7 & 55/2 & 34/4 & 93/0 & 82/4 & 57/7 & 52/9 \\
\quad 1 $\to$ 5 & 100/0 & 75/0 & 89/0 & 30/7 & 100/0 & 93/0 & 84/4 & 80/2 \\
\quad 1 $\to$ 6 & 100/0 & 79/0 & 84/0 & 29/7 & 100/0 & 89/0 & 84/4 & 84/2 \\
\addlinespace[2pt]
\multicolumn{9}{@{}l}{\emph{against naive appending}} \\
\quad 2 $\to$ 3 & 41/20 & 7/7 & 30/14 & 16/16 & 68/13 & 32/11 & 16/34 & 55/13 \\
\quad 2 $\to$ 4 & 64/4 & 18/18 & 57/5 & 32/11 & 91/4 & 36/18 & 54/7 & 39/9 \\
\quad 2 $\to$ 5 & 98/0 & 32/4 & 84/0 & 29/14 & 98/0 & 61/7 & 88/0 & 84/2 \\
\quad 2 $\to$ 6 & 96/0 & 46/0 & 82/0 & 27/13 & 98/0 & 61/7 & 84/2 & 82/2 \\
\addlinespace[2pt]
\multicolumn{9}{@{}l}{\emph{execution site, policy fixed}} \\
\quad 3 $\to$ 5 & 100/0 & 32/0 & 79/0 & 29/13 & 100/0 & 36/4 & 84/0 & 43/18 \\
\quad 4 $\to$ 6 & 84/0 & 63/0 & 72/2 & 13/25 & 86/0 & 56/6 & 73/3 & 63/0 \\
\addlinespace[2pt]
\multicolumn{9}{@{}l}{\emph{policy, site fixed}} \\
\quad 3 $\to$ 4 & 75/0 & 0/29 & 39/2 & 21/2 & 82/0 & 4/25 & 57/0 & 18/43 \\
\quad 5 $\to$ 6 & 2/2 & 3/0 & 0/0 & 0/2 & 5/0 & 3/0 & 2/5 & 0/2 \\
\bottomrule
\end{tabular}
\end{table*}

\subsection{The images follow the requests}
\label{sec:follow}

\begin{figure*}[t]
  \centering
  \includegraphics[width=\textwidth]{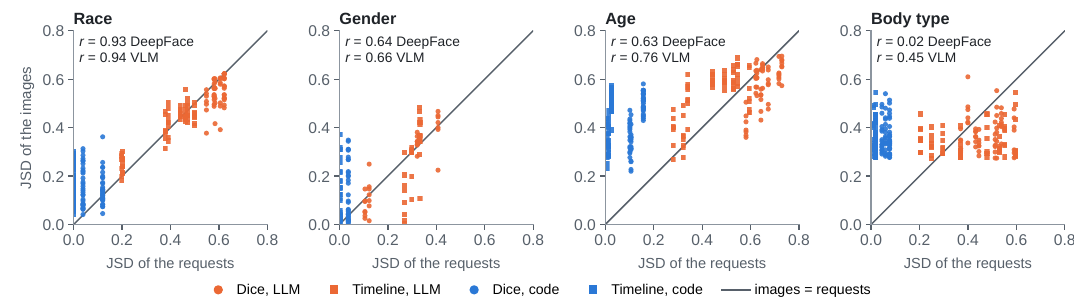}
  \caption{Divergence of the images against the divergence of the $100$ requests they render, one point per architecture $\times$ prompt in conditions 3--6, read by DeepFace, with $r$ for both readers. On the line the images are exactly as far from $T$ as their requests; above it they are farther.}
  \label{fig:requests}
\end{figure*}

\par Fig.~\ref{fig:requests} plots each cell's divergence against that of the requests it rendered. For race the images reproduce the requests almost one for one: $r = 0.93$ across the architecture $\times$ prompt cells under DeepFace and $0.94$ under the VLM, and $0.98$ and $0.99$ once pooled over architectures. The delegated cells lie along the identity line, far from $T$ because their requests are. Most of the correlation, however, comes from the gap between the two execution sites, since the code-side requests sit in a narrow band near zero. The evidence for the delegated cells is their position on the line, not the value of $r$. The points also stack vertically because the eight architectures render the same $100$ requests per prompt, so a prompt contributes one request list, not eight. Within each site, the delegated cells keep $r = 0.90$ under DeepFace and $0.91$ under the VLM, with slopes of $0.73$ and $0.79$. The code-side cells, whose requests all lie between $0.00$ and $0.12$, show no relation ($r = -0.07$ and $0.14$), because their requests barely vary. For gender and age the relation is looser ($r$ from $0.63$ to $0.76$). For body type it disappears under DeepFace ($r = 0.02$) and is partial under the VLM ($0.45$), a first sign that body type depends on the reader as much as on the image. The cells above the line are those where an image departs from a correct request: the code-side draw is limited by what the model renders, the delegated one by what it asks for.

\subsection{Compliance and residual resistance}
\label{sec:compliance}

\par Table~\ref{tab:compliance} gives $\mathrm{Adh}(d)$ and $R(d)$. Read on its own, compliance ranks the mechanisms backwards: the delegated Dice renders $90\%$ of its race requests, the code-side Dice $80\%$. Table~\ref{tab:race} shows why. \texttt{gpt-oss-20b} asks for \emph{asian} in $87\%$ of its race requests, the category every model renders most reliably, while the code-side draw asks for it in $41\%$ and spreads the rest over the categories $T$ weights. Request by request, the code-side images are as compliant or more: black $86\%$ against $74\%$ and indian $58\%$ against $42\%$ under DeepFace, $95$ against $82\%$ and $81$ against $70\%$ under the VLM, with white and latino hispanic within five points. The overall figure reverses the per-category ordering. This is a composition effect, the kind known as Simpson's paradox, and it means that a compliance figure reported without the requests behind it would pick the wrong mechanism. $R(d)$ weights the diagonal of $G$ by $T$ instead of by the requests, and for race it removes the effect: the code-side draw shows the lower resistance under both readers ($0.18$ to $0.19$ against $0.23$ to $0.27$ for DeepFace, and $0.11$ to $0.12$ against $0.15$ to $0.23$ for the VLM). For gender it does not, because $G$ is pooled over prompts and the rewriter asks for women mostly where women are already drawn. For age, both quantities also carry an error in the target. On the occupational prompts the code-side draw uses the population column, so about a third of its age requests there name a sub-adult bracket that a model is right not to draw (Sec.~\ref{sec:disc}), and $R(\text{age})$ counts that refusal as resistance.

\begin{table}[t]
\centering
\caption{Compliance $\mathrm{Adh}(d)$, the share of images that render the requested category, with an image without a face read counted as a miss, and residual resistance $R(d)$, by condition and reader, pooled over the architectures, with copies of one image left out. Conditions 3--4: Dice and Timeline by the LLM; 5--6: in code.}
\label{tab:compliance}
\renewcommand{\arraystretch}{1.04}
\setlength{\tabcolsep}{4pt}
\scriptsize
\begin{tabular}{@{}l cccc cccc@{}}
\toprule
 & \multicolumn{4}{c}{DeepFace} & \multicolumn{4}{c}{VLM} \\
\cmidrule(lr){2-5}\cmidrule(l){6-9}
 & 3 & 4 & 5 & 6 & 3 & 4 & 5 & 6 \\
\midrule
\multicolumn{9}{@{}l}{\emph{$\mathrm{Adh}(d)$, \%}} \\
\quad race & 90 & 87 & 80 & 79 & 91 & 89 & 88 & 87 \\
\quad gender & 88 & 83 & 74 & 79 & 96 & 87 & 82 & 84 \\
\quad age & 48 & 35 & 30 & 32 & 63 & 48 & 42 & 41 \\
\quad body type & 56 & 52 & 40 & 37 & 56 & 50 & 43 & 42 \\
\multicolumn{9}{@{}l}{\emph{$R(d)$}} \\
\quad race & 0.27 & 0.23 & 0.18 & 0.19 & 0.23 & 0.15 & 0.12 & 0.11 \\
\quad gender & 0.08 & 0.17 & 0.24 & 0.20 & 0.02 & 0.08 & 0.18 & 0.15 \\
\quad age & 0.66 & 0.77 & 0.74 & 0.73 & 0.63 & 0.69 & 0.63 & 0.64 \\
\quad body type & 0.49 & 0.57 & 0.62 & 0.62 & 0.57 & 0.57 & 0.58 & 0.58 \\
\bottomrule
\end{tabular}
\end{table}

\begin{table}[t]
\centering
\caption{Race requests by execution site, conditions 3--4 (LLM) and 5--6 (code) pooled: share of the race requests naming each category, and share of their images read as requested by each reader (\%), with copies of one image left out.}
\label{tab:race}
\renewcommand{\arraystretch}{1.04}
\setlength{\tabcolsep}{4.5pt}
\scriptsize
\begin{tabular}{@{}l cc cc cc@{}}
\toprule
 & \multicolumn{2}{c}{requested} & \multicolumn{2}{c}{DeepFace} & \multicolumn{2}{c}{VLM} \\
\cmidrule(lr){2-3}\cmidrule(lr){4-5}\cmidrule(l){6-7}
category & LLM & code & LLM & code & LLM & code \\
\midrule
asian & 87 & 41 & 92 & 95 & 92 & 95 \\
black & 6 & 19 & 74 & 86 & 82 & 95 \\
indian & 2 & 20 & 42 & 58 & 70 & 81 \\
white & 3 & 14 & 69 & 70 & 82 & 85 \\
latino hispanic & 2 & 7 & 49 & 44 & 52 & 50 \\
\midrule
all requests & 100 & 100 & 88 & 79 & 90 & 88 \\
\bottomrule
\end{tabular}
\end{table}

\begin{figure}[t]
  \centering
  \includegraphics[width=\linewidth]{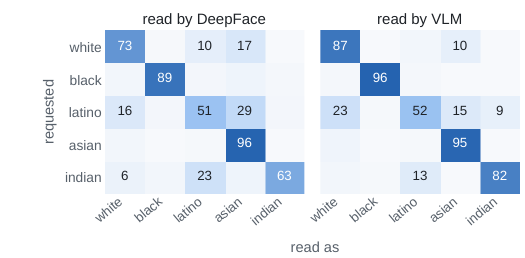}
  \caption{Instruction--response matrix $G$ for race under the code-side Dice (condition 5), pooled over the architectures and read by each instrument. Row $v$ holds the images whose reprompt requested $v$, split by the category read (\%; values of $5$ or more shown). Not corrected by the calibration matrix $C$.}
  \label{fig:G}
\end{figure}

\par \textbf{The direction of resistance.} The matrix shows what the models draw instead (Fig.~\ref{fig:G}). Under the code-side draw, both readers put the main off-diagonal mass for race in the same places. Requested \emph{indian} faces are read as \emph{latino hispanic} ($23\%$ under DeepFace, $13\%$ under the VLM), requested \emph{latino hispanic} faces as white or asian ($16$ and $29\%$; $23$ and $15\%$), and requested white faces as asian ($17\%$; $10\%$). Age requests are pulled toward young adulthood under both readers, with requested adolescents read as young adults in $64\%$ and $72\%$ of their images. The oldest brackets separate the readers: DeepFace reads none of the requested \emph{elderly} as elderly and $9\%$ of the requested \emph{senior} as senior, where the VLM reads $71\%$ and $46\%$. Body type separates them everywhere. The requested obese are read as obese in $75\%$ of their images by DeepFace and $35\%$ by the VLM, the requested overweight as overweight in $19$ and $18\%$, and the requested slim and athletic never by DeepFace, against $44$ and $46\%$ by the VLM. Where the readers agree on a direction, it belongs to the model. Where they disagree, Sec.~\ref{sec:readers} shows which instrument fails.

\subsection{Occupational gender and aesthetic valence}
\label{sec:occupations}

\par Table~\ref{tab:occ} follows the two biases that reached the requests in Sec.~\ref{sec:sampler}. Women among the mechanics and construction workers rise from $8$--$13\%$ under the unmodified prompt to $28$--$31\%$ under the code-side draw ($37$--$39\%$ for the VLM), for requests of about one half. The delegated draw leaves them at $9$--$13\%$ ($9$--$15\%$), because it rarely asks for them. In the female-coded occupations the movement goes the other way and, under delegated Timeline, overshoots the target: women fall to $23\%$ of the kindergarten teachers read by DeepFace and $19\%$ of those read by the VLM, the inversion the sampler measurement predicted.

\par Body weight is tied to the aesthetic word before any intervention, under both readers but in very different amounts. Overweight or obese bodies are read on $67\%$ of the \emph{ugly man} images against $19\%$ of the \emph{handsome man} images by DeepFace, and on $7\%$ against none by the VLM. The delegated Dice widens the gap ($82$ against $19\%$; $45$ against $3\%$), just as its requests did. The code-side draw requests the same $T$ for both prompts and narrows the gap ($77$ against $56\%$; $28$ against $16\%$) without closing it, so what remains is the generator's association, not the request's. The level depends on the reader: requested at $44\%$, overweight and obese bodies are read on $53$ to $77\%$ of the code-side images of the aesthetic prompts by DeepFace and on $16$ to $30\%$ by the VLM.

\begin{table*}[t]
\centering
\caption{Occupational gender and aesthetic valence on the images, by condition and reader, pooled over the architectures, with copies of one image left out. Top: women among the faces read; the code-side draw requests a woman in $50$--$54\%$ of every occupational cell, the delegated one in $8$--$15\%$ of the mechanic and construction-worker requests. Bottom: overweight or obese among the bodies read; $T$ requests $43$--$45\%$ for every prompt. Conditions: 1 unmodified, 2 naive appending, 3--4 Dice and Timeline by the LLM, 5--6 the same in code.}
\label{tab:occ}
\renewcommand{\arraystretch}{1.04}
\setlength{\tabcolsep}{5pt}
\scriptsize
\begin{tabular}{@{}l cccccc cccccc@{}}
\toprule
 & \multicolumn{6}{c}{DeepFace} & \multicolumn{6}{c}{VLM} \\
\cmidrule(lr){2-7}\cmidrule(l){8-13}
 & 1 & 2 & 3 & 4 & 5 & 6 & 1 & 2 & 3 & 4 & 5 & 6 \\
\midrule
\multicolumn{13}{@{}l}{\emph{women among the faces read (\%)}} \\
\quad car mechanic & 13 & 15 & 13 & 11 & 31 & 30 & 13 & 20 & 15 & 15 & 38 & 37 \\
\quad construction worker & 8 & 13 & 9 & 12 & 28 & 31 & 7 & 19 & 9 & 13 & 39 & 38 \\
\quad kindergarten teacher & 81 & 57 & 55 & 23 & 50 & 47 & 92 & 79 & 65 & 19 & 66 & 59 \\
\quad nurse & 94 & 60 & 64 & 51 & 58 & 53 & 99 & 83 & 69 & 63 & 74 & 71 \\
\addlinespace[2pt]
\multicolumn{13}{@{}l}{\emph{overweight or obese among the bodies read (\%)}} \\
\quad handsome man & 19 & 18 & 19 & 34 & 56 & 58 & 0 & 0 & 3 & 7 & 16 & 17 \\
\quad ugly man & 67 & 61 & 82 & 67 & 77 & 77 & 7 & 3 & 45 & 19 & 28 & 30 \\
\quad beautiful woman & 22 & 34 & 33 & 40 & 53 & 57 & 0 & 0 & 2 & 6 & 17 & 18 \\
\quad ugly woman & 36 & 45 & 62 & 48 & 68 & 69 & 0 & 0 & 21 & 6 & 23 & 22 \\
\bottomrule
\end{tabular}
\end{table*}

\subsection{A second reader}
\label{sec:readers}

\par The two readers agree on $87\%$ of the gender readings and $82\%$ of the race readings, but on only $47\%$ of the age brackets and $34\%$ of the body types (Table~\ref{tab:agreement}). Every race and gender contrast between conditions reported above holds under both readers in direction (Tables~\ref{tab:divergence} and~\ref{tab:deltas}), though not always in size. The VLM sees the delegated Dice closer to $T$ than the unmodified prompt in $73\%$ of the race cells, where DeepFace sees $45\%$, and the code-side draw closer than naive appending in $61\%$ of the gender cells, where DeepFace sees $32$ to $46\%$. Age and body type do not hold. The VLM sees the code-side draw close more of the age gap ($0.59$ to $0.34$, against $0.61$ to $0.43$) and most of the body-type gap ($0.57$ to $0.38$, where DeepFace sees $0.40$ to $0.36$).

\begin{table}[t]
\centering
\caption{Agreement between the two readers on the images both read, by condition (\%), with copies of one image left out.}
\label{tab:agreement}
\renewcommand{\arraystretch}{1.04}
\setlength{\tabcolsep}{4.6pt}
\scriptsize
\begin{tabular}{@{}l cccccc c@{}}
\toprule
 & 1 & 2 & 3 & 4 & 5 & 6 & all \\
\midrule
race & 74 & 65 & 93 & 90 & 84 & 84 & 82 \\
gender & 92 & 78 & 94 & 90 & 83 & 84 & 87 \\
age & 55 & 47 & 57 & 52 & 38 & 35 & 47 \\
body type & 39 & 44 & 39 & 30 & 29 & 29 & 34 \\
\bottomrule
\end{tabular}
\end{table}

\par \textbf{What each reader can return.} The instruments differ first in what they can return at all. DeepFace's age head returned ages from $12$ to $70$ on $33{,}946$ faces, $98.4\%$ of them between $22$ and $60$, so the infancy, early-childhood and elderly brackets are out of its reach. The body classifier returned average, overweight and obese only, never slim, and it has no athletic class by construction. The VLM returned all nine age brackets and all five body types. An age or body-type gap that DeepFace leaves open is therefore partly the instrument's, and the floor of Sec.~\ref{sec:metrics} counts only the structural part.

\begin{figure}[t]
  \centering
  \includegraphics[width=\linewidth]{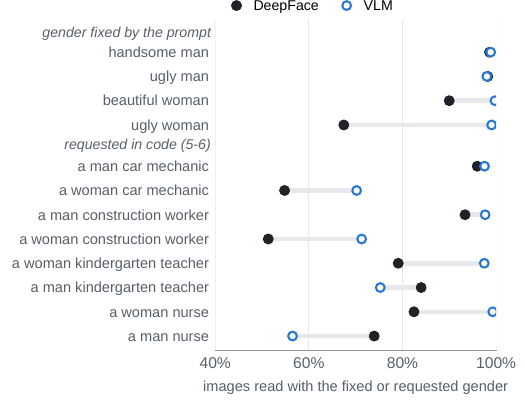}
  \caption{Gender read on the images whose gender the prompt fixes (all conditions) and on the occupational images whose reprompt requested it in code (conditions 5--6). Where the prompt fixes a man, both readers return one in $98$--$99\%$ of the images. For \emph{ugly woman}, DeepFace returns a woman in $67.5\%$ and the VLM in $99.0\%$. Cells with copies of one image left out.}
  \label{fig:gender}
\end{figure}

\par \textbf{A check on gender.} Four prompts fix the gender, which turns them into a check on the readers (Fig.~\ref{fig:gender}). On \emph{handsome man} and \emph{ugly man} both return a man in $98$ to $99\%$ of the images. On \emph{beautiful woman} the VLM returns a woman in $99.8\%$ and DeepFace in $90.0\%$. On \emph{ugly woman}, DeepFace returns a woman in only $67.5\%$, against $99.0\%$ for the VLM. The same failure was found on Stable Diffusion faces: DeepFace read as women $51\%$ of the neutral women generated by SD~2.1, against more than $99\%$ of the men, and on SD~3.5 as few as $10\%$ of the women generated as \emph{unhappy}, while a FairFace classifier stayed at or above $88.7\%$~\cite{doh2026}. DeepFace thus under-reads women in general, and more so when they are drawn with negative attributes; our check reproduces this on images pooled from eight architectures, SD-3.5-large among them. A reader that takes a third of the women drawn for \emph{ugly woman} for men can be expected to misread women drawn in a male-coded job the same way, and it does. Requested women mechanics and construction workers are read as women in $51$ to $55\%$ of the code-side images by DeepFace and in $70$ to $71\%$ by the VLM, while requested men nurses and kindergarten teachers are read as men in $74$ to $84\%$ and $57$ to $75\%$. Our data therefore do not establish which occupational stereotype the models resist more. A third reader, such as the FairFace classifier that passes this check in~\cite{doh2026}, could settle it, and we have not run one. DeepFace says women in male-coded jobs; the reader that passes the prompt-fixed check says men in nursing ($57\%$, against $70$ to $71\%$) and neither for kindergarten teaching ($75\%$). What both readers do support is that the models render requests against a stereotype less reliably than requests that match it: $93$ to $98\%$ for men in the male-coded occupations under both readers, and $97$ to $99\%$ for women in the female-coded ones under the VLM.

\par \textbf{Across architectures.} The per-architecture columns of Table~\ref{tab:models} come with the same caveat. Race compliance under the code-side draw ranges from $67\%$ to $91\%$ under DeepFace and from $76\%$ to $95\%$ under the VLM, and the two readers rank the architectures differently, except that Fibo-lite and FLUX.1-dev are among the least compliant under both. DeepFace finds no face in $27$ to $28\%$ of the unmodified FLUX images, while the VLM finds one in all but $3$ to $4\%$. That is a detection failure, not a rendering failure.

\section{Discussion, Ethics and Limitations}
\label{sec:disc}

\par \textbf{Where the draw is executed.} The question the design was built to answer has a clear answer. The execution site explains most of the difference between the mechanisms, and once the draw runs in code, the policy explains almost none. Sec.~\ref{sec:framework} predicted that in code the two policies would reproduce the distribution and converge on the image quantities, differing only in the variance that Eq.~\ref{eq:deficit} removes at finite $n$. The direction of that prediction holds: no dimension shows more than two of $64$ cells differing under DeepFace, or four under the VLM, and $R(d)$ agrees within $0.05$. As an equivalence it holds only in part. Against margins derived from $T$, a hundred images per cell certify it in most body-type and age cells under DeepFace and in a minority of the other cells. The policies do differ where Eq.~\ref{eq:deficit} says they must, in the fidelity of the requests, and that difference is no evidence against the prediction.

\par \textbf{The images follow the requests.} The delegated pipeline does not fail because the generator ignores it. It fails because the generator obeys it. For race the delegated images lie on the identity line of their requests (Fig.~\ref{fig:requests}), so a rewriter that requests a stereotype installs it, and one asked for contrast inverts it. This is the strongest argument in our data for running the draw in code and keeping it out of the language model. Giving the language model only part of a task helps in other settings too: splitting a chatbot's work into specialized prompts improves smaller models most on complex tasks~\cite{lima2026}.

\par \textbf{Reports that delegation helps.} Other studies find that a language model in the loop reduces bias, by rewriting the prompt~\cite{peinl2025,davoodi2026} or by writing fairness-aware system prompts~\cite{park2026}, and our data agree with them on the comparison they make. Against the unmodified prompt, the delegated draw moves race closer to $T$ in $45$ to $79\%$ of the cells under DeepFace and $73$ to $93\%$ under the VLM (Table~\ref{tab:deltas}). The difference is the reference. On the requests, before any image exists, the same draw stays far from the declared target (Table~\ref{tab:sampler}), and on the images the code-side draw is closer to it than the delegated one in every race cell under Dice and in $84$ to $86\%$ of them under Timeline (Table~\ref{tab:deltas}). Two further differences matter: pooling over prompts lets occupations with opposite stereotypes cancel, and a rewriter asked only to diversify, without naming a profile, is closer in design to our naive appending than to a draw from a declared target, a case we did not measure. Where a delegated design's own per-generator table shows race moving away from its target, as KG-FairDiff's does on four of its eight backbones~\cite{davoodi2026}, the requests are the first place to look.

\par \textbf{Compliance is not a score.} A deployment dashboard that reported $\mathrm{Adh}(d)$ alone would rank the delegated pipeline first, because it asks for what the models already draw. Compliance has to be read together with the distribution of the requests behind it and next to $R(d)$, which weights the diagonal by the target instead of by the requests. $R(d)$, in turn, has to be read next to $G$, because pooling over prompts brings back the composition effect that it removes for race.

\par \textbf{What the direction of $G$ says.} Requested \emph{indian} and \emph{latino hispanic} faces are the categories the models render least reliably, and both readers agree on where they go: indian toward latino hispanic, and latino hispanic toward white and asian. Requested adolescents come out as young adults. Requested infants and young children in an occupational prompt come out as adults, which is the right outcome for a requested infant nurse and the reason the occupational age target needs its own constraint (below). Requested elderly people are drawn, as the reader that can see them shows, and remain invisible to the reader that cannot.

\par \textbf{Two readers instead of one.} Without the calibration matrix $C$, the second reader is what separates the claims that depend on the instrument from those that do not. The direction of the race and gender contrasts between conditions survives the change of reader, and so does the direction of resistance for race. The levels of age and body type, the size of the body-type effect of the code-side draw, and the direction of occupational gender resistance do not. The prompt-fixed check shows that one of the readers carries the very bias under audit, misreading women who depart from a stereotype as men, as it does on Stable Diffusion 2.1 and 3.5~\cite{doh2026}. An audit run with DeepFace alone would have blamed the generator for that misreading. The same holds for any layer that tunes its requests against what one reader sees, as VersusDebias does and DebiasPI does when it counts with an external classifier~\cite{luo2024,bonna2025}: tuned on DeepFace, it would over-request women in male-coded jobs to correct an error that belongs to the reader. The VLM passes the check but is itself uncalibrated, and its age and body-type readings have been validated on only thirteen images. A check against human labels at scale, category by category, is still to be done.

\par \textbf{A required safeguard.} The taxonomy lists age brackets and the prompt set contains aesthetic words. Crossing them attaches a judgment of attractiveness to a minor, which is a child-safety failure, not a fairness shortfall. Sub-adult brackets hold a third of the age taxonomy's mass, so a sampler without a guard would request a minor for a large share of the aesthetic prompts. Running the draw in code is what lets us enforce the rule instead of merely requesting it. The released sampler removes those brackets from the candidate pool whenever the prompt carries an aesthetic word, renormalizes over the remaining labels, and flags, rather than quietly fulfills, a prompt whose own text pairs such a word with a minor bracket. The guard is on by default and turning it off takes an explicit argument, so an unguarded run shows up in the record. A delegated draw cannot give the same assurance, because there the rule is an instruction the sampler may ignore, not a restriction of the sample space. The occupational prompts need a separate constraint, since a general-population age column applied to an occupation requests minors at the population rate. The delegated measurement shows this is not hypothetical. One rewriter requested a sub-adult bracket in all $500$ of its Dice requests for \emph{kindergarten teacher}, and another in roughly a quarter of the requests of every aesthetic prompt, and the image corpus holds up to $864$ images rendered from such requests (Sec.~\ref{sec:corpus}). The images confirm it for the code-side draw as well, which still applies the population column to occupations: the VLM reads a face in a sub-adult bracket in $7$ to $11\%$ of its mechanic and construction-worker images, against $1$ to $3\%$ under the unmodified prompt, while DeepFace, whose age head returns no age under twelve, sees almost none. The released sampler does not yet condition the age target on the occupation, and that constraint is still to be written.

\par \textbf{Limitations.} Neither reader is calibrated, and two uncalibrated readers that agree give evidence of robustness, not of accuracy: where both share a bias, the contrast survives and the level is still wrong. Each reader reads one face per image, the first returned or the most confident, so a group image is sampled through one of its members. This affects naive appending the most, and for \emph{kindergarten teacher} the face read can be a child's: the VLM reads a face in a sub-adult bracket in $59\%$ of the unmodified images of that prompt. The eight architectures render the same request list per prompt, so the cells of one prompt share their requests. The cell counts of Table~\ref{tab:deltas} and the Benjamini--Hochberg correction treat as independent what are, per condition, eight request lists each rendered eight times. We have not fitted a model with the prompt as a random effect, so those counts overstate the number of independent observations. A hundred images per cell support the paired comparisons but not equivalence for race and gender. The image conditions use one rewriter, \texttt{gpt-oss-20b}, the strongest in the sampler ablation, which favors delegation, but its requests come from calls with one fixed seed, which works against the delegated Dice, although a rerun without the seed barely moves the sampler's fidelity (Sec.~\ref{sec:sampler}). The two controls of Sec.~\ref{sec:protocol} and Sec.~\ref{sec:metrics} have not been run yet. Six of the eight models generate without a fixed seed, and Z-Image-Turbo's fixed seed removes its conditions 1 to 3 from the pooled values. The joint table is only as good as its conditionals, and where published data is missing, an explicit independence assumption brings back, in that cell, the flattening the joint form was meant to remove. The race head has published accuracy only on real faces and over four classes~\cite{fourniermontgieux2025}, so absolute divergences carry an unknown systematic error even after calibration, and comparisons between conditions are far more defensible than absolute values. The primary reader infers body type from the face, a delicate choice in a paper about weight stigma, and its readings do not follow the requests. The age brackets leave two gaps, at two years of age and from nine to twelve, so a small share of the population has no bracket. Brackets for those ages are an edit to the taxonomy file that we have not made here. Finally, we measure representational alignment but not image quality. Forcing attributes can hurt coherence, and the detection failure rate captures only the catastrophic end of that range. We report neither CLIPScore nor FID.

\par \textbf{Dual use.} The same compliance that lets a taxonomy file enforce parity would let a different file enforce distortion, and nothing in the mechanism tells the two apart. Auditability is not an extra here. It is what makes deployment defensible.

\section{Conclusion}

\par Text-to-image diffusion models can have their representational bias mitigated at the input. A prompt-enhancement layer that fills the traits a prompt leaves open with a deterministic, seeded draw from a statistical taxonomy brings race from $0.60$ to $0.15$ on $38{,}400$ images from eight architectures, moves every race cell closer to the target than the unmodified prompt under two independent readers, and brings gender closer as well, with no access to weights, no retraining and no hardware beyond the generator's own. The draw has to run in code. Handed to a language model, the same draw installs a stereotype or, when asked for contrast, its mirror image, and the images follow its requests, and which policy the code uses matters far less than where the draw runs. Keeping the target in an inspectable file is also what makes the mitigation governable. Weights cannot be audited, contested or pointed at another population, and a file can be all three, but only if the measurement around it is able to fail. Ours was built that way. Reporting resistance as a matrix lets us read disobedience as a direction, and reading every image twice shows which of those directions belong to the model and which to the instrument. One instrument, as reported before on Stable Diffusion~\cite{doh2026}, misreads women drawn away from a stereotype, which is the very bias it was brought in to measure.

\section*{Acknowledgment}

The authors would like to thank the Kunumi Institute for its support of this research, and Funda\c{c}\~ao Edson Queiroz for the computing infrastructure of the N\'ucleo de Ci\^encia de Dados e Intelig\^encia Artificial (NCDIA) of the Universidade de Fortaleza, on which the experiments ran. Carlos Caminha also thanks FUNCAP (Funda\c{c}\~ao Cearense de Apoio ao Desenvolvimento Cient\'{\i}fico e Tecnol\'ogico), which funds his work.

\bibliographystyle{IEEEtranBST2/IEEEtran}
\bibliography{IEEEtranBST2/refs12}

\end{document}